\documentclass{article}

\PassOptionsToPackage{numbers, compress}{natbib}
\usepackage[main, final]{neurips_2026}

\usepackage[utf8]{inputenc}
\usepackage[T1]{fontenc}
\usepackage{hyperref}
\usepackage{url}
\usepackage{booktabs}
\usepackage{amsmath}
\usepackage{amsfonts}
\usepackage{amssymb}
\usepackage{graphicx}
\usepackage{multirow}
\usepackage{makecell}
\usepackage{nicefrac}
\usepackage{microtype}
\usepackage{xcolor}
\usepackage{wrapfig}

\definecolor{darkblue}{rgb}{0, 0, 0.5}
\hypersetup{colorlinks=true, citecolor=darkblue, linkcolor=darkblue, urlcolor=darkblue}

\newcommand{\para}[1]{

\noindent\textbf{#1}}
\newcommand{\piFIM}{1.002}

\newcommand{\rhoFIM}{0.90}

\newcommand{\penaltyCutFIM}{10}
\newcommand{\piSM}{1.015}

\newcommand{\rhoSM}{0.54}

\newcommand{\premiumSM}{1.5}

\newcommand{\piMoD}{1.014}

\newcommand{\rhoMoD}{0.58}

\newcommand{\effRepThreeQuarterMoD}{1.6}

\newcommand{\rhoThreeQuarterMoD}{0.48}

\newcommand{\effRepThreeQuarterSM}{1.7}

\newcommand{\rhoThreeQuarterSM}{0.43}

\newcommand{\nRunsObjective}{584}
\newcommand{\nRunsAll}{1176}

\definecolor{mygray}{gray}{0.6}

\title{Language Denoising Objectives Extend the Value of Limited Data}

\author{Justin Lovelace$^{1}$\thanks{Corresponding author: \texttt{jl3353@cornell.edu}}\;, Christian Belardi$^{1}$, Srivatsa Kundurthy$^{2}$, \\
\textbf{Shriya Sudhakar$^{2}$, Kilian Q. Weinberger$^{1}$} \\
$^{1}$Cornell University \quad $^{2}$Stanford University
}

\begin{document}

\maketitle

\begin{abstract}
Causal language modeling (CLM) became the dominant pretraining objective when high-quality training data was abundant relative to compute. Now that compute outpaces the supply of unique data, modern training recipes routinely repeat data, and under repetition CLM is prone to overfitting. In this work, we propose to supplement CLM with denoising objectives, such as span masking, which resample corruptions on every pass to resist overfitting. Through a scaling study across model sizes, unique data budgets, and repetition counts, we show that supplementing CLM with denoising objectives reduces overfitting by nearly half at a negligible cost in single-epoch training. Models can therefore train for more epochs on the same data and reach lower loss than with CLM alone. These gains carry over to downstream math reasoning when a small domain corpus is repeated during pretraining or midtraining. Supplementing CLM with denoising is a drop-in change that extends the value of limited data. Our code is available at \url{https://github.com/justinlovelace/language-denoising-scaling}.
\end{abstract}

\section{Introduction}
\label{sec:introduction}

During the initial rise of large-scale language models, the choice of pretraining objective was highly contested. BERT-style masked language modeling~\citep{devlin2019bert}, T5 span masking~\citep{raffel2020t5}, UL2's mixture of denoisers~\citep{tay2023ul2}, prefix language modeling~\citep{raffel2020t5}, and GPT's causal language modeling (CLM) ~\citep{brown2020language} were all explored concurrently. The field converged on CLM for its strong scaling properties~\citep{brown2020language}, but that convergence occurred in an era when high-quality web text was abundant relative to compute and every training token was unique. Today, compute has outpaced the supply of high-quality unique text, making aggressive quality filtering~\citep{penedo2024fineweb}, upsampling of curated subsets~\citep{olmo20242}, and midtraining on specialized domain corpora~\citep{lewkowycz2022solving, allal2025smollm} standard practice. Training for multiple passes over high-value data, however, exposes a key weakness of CLM: it overfits rapidly to repeated tokens~\citep{companion_scaling_law, kim2026pretraining}.

Denoising objectives, such as fill-in-the-middle (FIM)~\citep{bavarian2022efficient}, span masking (SM)~\citep{raffel2020t5}, and mixture-of-denoisers (MoD)~\citep{tay2023ul2}, mask random spans of a document and train the model to reconstruct them at the end of the sequence (Figure~\ref{fig:firstfig}). Because the masked spans are resampled on every pass, each epoch presents a fresh view of the same text, naturally resisting overfitting. To improve robustness to repeated data, we supplement CLM by mixing denoising sequences with standard CLM sequences during pre-training. This requires no architectural changes and no additional data.

To quantify how supplementing CLM with denoising affects performance under data constraints, we conduct a scaling study across training objectives, model sizes, unique data budgets, and repetition counts. We extend a prior data-constrained scaling law~\citep{companion_scaling_law} to model the impact of integrating denoising objectives into pre-training. We find that denoising objectives incur only a minor loss penalty on fresh data while significantly reducing overfitting under repetition. As a result, denoising objectives overtake pure CLM after a few passes over the data and achieve lower perplexity in data-constrained regimes.

Varying the amount of denoising controls this trade-off. As denoising increases, the single-epoch overhead grows linearly while overfitting decays exponentially. Our scaling law therefore prescribes higher denoising fractions and more epochs as data constraints tighten. Moreover, we also find that denoising is complementary with traditional regularization such as weight decay~\citep{kim2026pretraining}.

Finally, we show that this repetition tolerance transfers to downstream tasks when a scarce domain corpus is repeated during pretraining or midtraining. Both when upsampling math data during pretraining and when midtraining pretrained models on repeated domain mixtures, supplementing CLM with denoising outperforms CLM-only training on downstream mathematical reasoning \citep{cobbe2021gsm8k}. Together, our findings show that the optimal pretraining objective changes when data is scarce, and that supplementing CLM with denoising objectives is a simple drop-in improvement for data-constrained training.

\section{Related Work}
\label{sec:background}

\para{Neural scaling laws.} Cross-entropy loss for transformer language models follows a predictable power law in model size and training data~\citep{kaplan2020scaling}. \citet{hoffmann2022training} refined this into the Chinchilla scaling law:
\begin{equation}
    L(N, D) = E + \frac{A}{N^\alpha} + \frac{B}{D^\beta},
    \label{eq:chinchilla}
\end{equation}
where $N$ is the number of model parameters, $D$ is the number of training tokens, $E$ is the irreducible loss (data entropy), and $\alpha, \beta$ govern the diminishing returns of model capacity and data. Equation~\ref{eq:chinchilla} assumes every training token is unique. In practice, when high-quality data is limited and training proceeds for multiple epochs over the same corpus, this assumption is violated and the law no longer characterizes the loss accurately.

\para{Scaling under data repetition.} \citet{muennighoff2023scaling} extend the Chinchilla form to the data-constrained regime by replacing the raw token count with a saturating effective-data quantity, capturing the diminishing marginal value of repeated tokens. Their formulation collapses two distinct phenomena---the continued learning from repeated tokens and the cost of overfitting---into a single saturating term, and as a result cannot represent the regime where loss \emph{increases} with excessive repetition. A recent alternative~\citep{companion_scaling_law}, summarized in Section~\ref{sec:method}, decouples these two effects via an additive overfitting penalty and serves as the analytical tool of this paper. \citet{kim2026pretraining} explored pre-training under data constraints and found that the optimal weight decay can be an order of magnitude larger than standard pretraining. \citet{min2026scaling} demonstrated that a number of other pre-training choices such as batch size and weight tying should be modified for data-constrained settings.

\para{Objectives under repetition.} \citet{xue2023repeat} find that UL2 degrades faster than T5 span corruption under repetition in encoder--decoder models; we instead mix these objectives with CLM in decoder-only models. Recent work finds that masked diffusion language models tolerate far more epochs than autoregressive models~\citep{prabhudesai2026diffusion}, attributing this to random masking acting as data augmentation. We maintain a standard causal decoder and autoregressive modeling. UL2R~\citep{tay2023transcending} continues training a CLM-pretrained model with a mixture of denoisers, but does not study repetition.

\section{Experimental setup}
\label{sec:setup}

\begin{figure*}[t]
    \centering
\includegraphics[width=\linewidth]{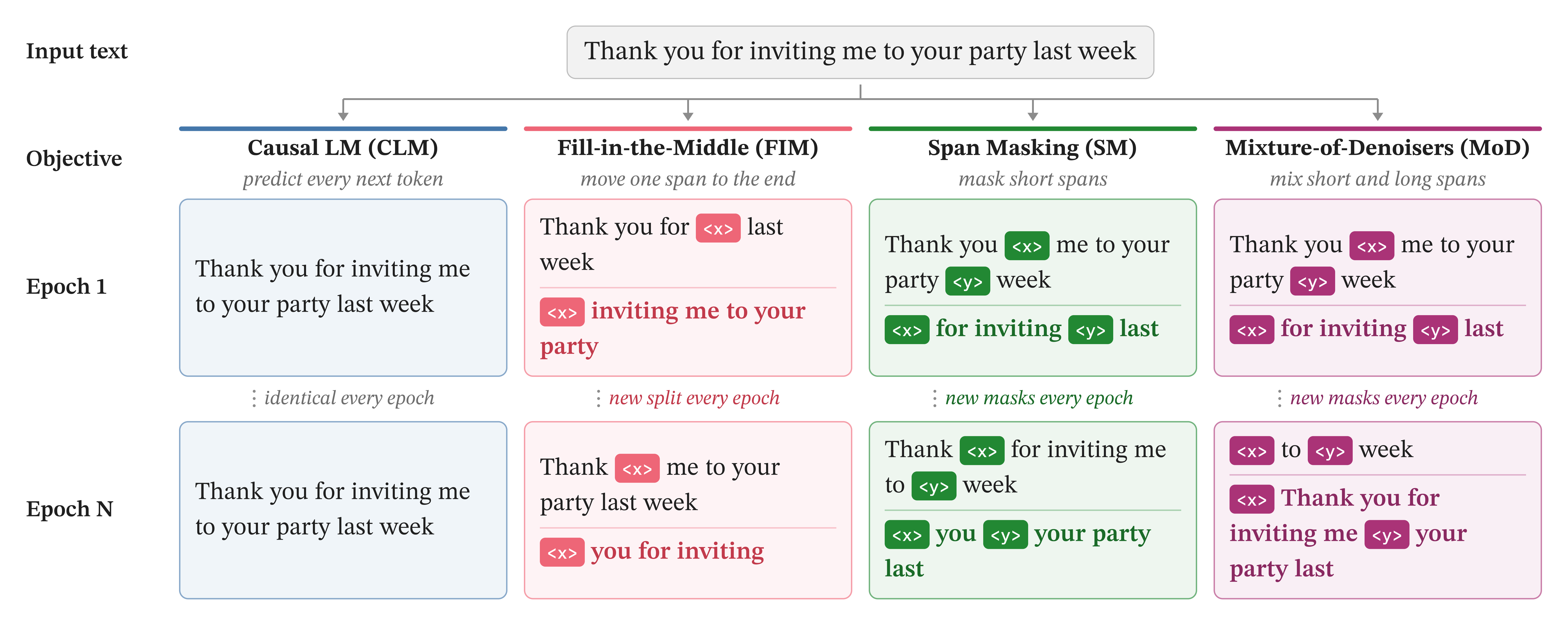}
    \caption{\textbf{Comparison of training objectives across epochs.} Causal Language Modeling (first column) repeats the exact same sequence on every pass. Denoising objectives (columns 2--4) replace random spans with sentinel tokens (\textlangle{}x\textrangle{}, \textlangle{}y\textrangle{}) and move them to the end of the sequence for autoregressive reconstruction, resampling a fresh corruption on each epoch. Example adapted from \citet{raffel2020t5}.}
    \label{fig:firstfig}
\end{figure*}

\para{Training objectives.} As illustrated in Figure~\ref{fig:firstfig}, standard causal language modeling (CLM, first column) presents the exact same sequence of tokens on every pass over the training corpus. We supplement CLM with one of three denoising objectives that expose the model to a fresh view of each document on every epoch. By default, we format half of the sequences in each training batch with the denoising objective and leave the other half as standard CLM. This preserves standard next-token-prediction while introducing infilling~\citep{bavarian2022efficient}. We refer to each 50\%-denoising recipe by the name of its denoising objective (FIM, SM, or MoD), and explore the impact of the denoising rate in Section~\ref{sec:scaling_mixture}.

All three denoising objectives share the exact same sequence format (Figure~\ref{fig:firstfig}, columns 2--4): in a given sequence, one or more contiguous spans of tokens are replaced in place by unique sentinel tokens (\textlangle{}x\textrangle{}, \textlangle{}y\textrangle{}, \dots), and the removed spans are appended to the end of the sequence after their corresponding sentinels. The model is then trained left-to-right with standard next-token cross-entropy loss over the rearranged sequence, reconstructing the masked spans at the end conditioned on the prior bidirectional context. Because the masked positions are resampled on every pass, the model sees a different training sequence every epoch. The three objectives are variations of this single template and differ only in \emph{how many} spans are masked and \emph{how long} those spans are:

\textbf{Fill-in-the-Middle (FIM)}~\citep{bavarian2022efficient} is widely used in modern pretraining to support code and text infilling. It masks a \emph{single} contiguous span per sequence (Figure~\ref{fig:firstfig}, second column). A sequence is split at random into three parts---a prefix, a middle span, and a suffix---and rearranged into \texttt{[prefix]\,\textlangle{}x\textrangle{}\,[suffix]\,\textlangle{}x\textrangle{}\,[middle]}. Because FIM only ever removes one span, however, most adjacent token pairs remain intact across passes.

\textbf{Span Masking (SM)}~\citep{raffel2020t5} generalizes this single-span masking to \emph{multiple short spans} per sequence (Figure~\ref{fig:firstfig}, third column). Specifically, 15\% of tokens in the sequence are masked in randomly placed contiguous spans of mean length~3, each replaced by its own sentinel (\textlangle{}x\textrangle{}, \textlangle{}y\textrangle{}, \dots) and predicted in order at the end. Corrupting many short spans per sequence rather than a single middle span yields more diverse corruptions across epochs.

\textbf{Mixture-of-Denoisers (MoD)}~\citep{tay2023ul2, zhang2025t5gemma} is identical to span masking except that the (mean span length, corruption rate) pair is not fixed at (3, 15\%). Instead, each sequence uniformly samples one of four configurations: (3, 15\%), (12, 50\%), (32, 15\%), or (32, 50\%). As shown in Figure~\ref{fig:firstfig} (fourth column), a document might have short, sparse spans like SM or much longer spans. Mixing short and long spans at low and high corruption rates exposes the model to both local infilling and long-range reconstruction.

All objectives are trained on identical (model, data, hyperparameter) configurations and differ only in how each input sequence is corrupted and supervised. In the corrupted context, the randomly inserted sentinel tokens are masked out from the language modeling loss, so the model is not trained to predict them. Because the sentinels slightly lengthen denoised sequences, we measure compute as $C = 6ND\tau_{\text{obj}}$, where $D$ counts raw tokens and $\tau_{\text{obj}}$ is the expected number of processed tokens per raw token (e.g., $1.003$ for FIM and $1.032$ for MoD at 50\% denoising; see Table~\ref{tab:token_multiplier}).

\para{Pretraining sweep.} We pretrain decoder-only language models using the Llama~2 architecture and tokenizer~\citep{touvron2023llama} across a grid of model sizes, unique data budgets, and repetition counts. All models are trained on the FineWeb dataset~\citep{penedo2024fineweb}, a large-scale filtered web corpus. We sweep over model sizes $N$ from 15M to 1B parameters, unique data budgets $U_D$ from 50M to 6B tokens, and repetition counts $R_D \in \{0, 1, 3, 7, 11, 15\}$. We report the final validation loss at the end of training. Detailed model architectures, hyperparameter configurations, and training procedures are provided in Appendix~\ref{app:training_details}, and the full set of (model, $U_D$, $R_D$) configurations run for each objective is listed in Appendix~\ref{app:sweep_grid}.

\section{Comparing objectives through a shared scaling law}
\label{sec:method}
\label{sec:shared_law}

Denoising objectives change pretraining in two opposing ways: diverting training from next-token prediction incurs a small overhead compared to standard language modeling, while resampling the corruption on every pass reduces overfitting when data is repeated. To disentangle and quantify both effects, we build on the repeated-data scaling law of \citet{companion_scaling_law}, which decomposes validation loss into the Chinchilla law~\citep{hoffmann2022training} plus an additive overfitting penalty:
\begin{equation}
    L(N, U_D, R_D) =
    \underbrace{E}_{\substack{\text{(irreducible} \\ \text{loss)}}}
    + \underbrace{\frac{A}{N^\alpha} + \frac{B}{\bigl(U_D (1 + R_D)\bigr)^\beta}}_{\substack{H(N,\,U_D,\,R_D) \\ \text{(Chinchilla reducible loss)}}}
    + \underbrace{P \, R_D^{\delta} \left(\frac{N}{U_D^{\gamma}}\right)^{\kappa}}_{\substack{G(N,\,U_D,\,R_D) \\ \text{(overfitting penalty)}}},
    \label{eq:additive_law}
\end{equation}
where $N$ is the parameter count, $U_D$ is the number of unique training tokens, and $R_D$ is the number of additional passes over them ($R_D = 0$ is single-epoch training). The term $E+H(N, U_D, R_D)$ is the Chinchilla law, which assumes fresh training data. The penalty $G(N, U_D, R_D)$ captures the cost of overfitting: $R_D^\delta$ grows with the number of repetitions, and $(N/U_D^\gamma)^\kappa$ grows with the model's capacity per unique token. At $R_D = 0$, $G(N, U_D, 0)$ vanishes, recovering Chinchilla for single-epoch training.

\definecolor{mixturepremium}{HTML}{2166AC}
\definecolor{mixturesuppression}{HTML}{187A59}
\para{A two-parameter extension per objective.} Fitting Equation~\ref{eq:additive_law} independently to each objective requires eight parameters per objective ($A, \alpha, B, \beta, P, \delta, \kappa, \gamma$; Appendix~\ref{app:objective_independent}), which makes objectives difficult to compare directly. We find, however, that every objective's fitted scaling exponents agree with CLM's within bootstrap uncertainty. We therefore model each objective as CLM's law rescaled by two scalar multipliers,
\begin{equation}
    L(N, U_D, R_D) = E
    + \textcolor{mixturepremium}{\underbrace{\pi}_{\text{single-epoch premium}}}\, H(N, U_D, R_D)
    + \textcolor{mixturesuppression}{\underbrace{\rho}_{\text{overfitting multiplier}}}\, G(N, U_D, R_D),
    \label{eq:pi_rho_law}
\end{equation}
where $H(N, U_D, R_D)$ and $G(N, U_D, R_D)$ are CLM's fitted functions from Equation~\ref{eq:additive_law} and $\pi = \rho = 1$ recovers CLM. Here, \textcolor{mixturepremium}{$\pi > 1$ scales the Chinchilla reducible loss $H(N, U_D, R_D)$}---capturing the constant overhead of diverting training from next-token prediction---and \textcolor{mixturesuppression}{$\rho < 1$ scales the overfitting penalty $G(N, U_D, R_D)$}. 
Because every objective shares CLM's $H(\cdot)$ and $G(\cdot)$, these two numbers fully characterize each objective's difference from CLM. We fit the CLM law once and reuse it throughout the paper. We fit $\pi$ on each objective's single-epoch runs ($R_D = 0$) which isolates $H(\cdot)$, and then fit $\rho$ across all runs. Below, we verify each component of Equation~\ref{eq:pi_rho_law} and compare the fitted multipliers across objectives.

\begin{figure}[t]
    \centering
    \includegraphics[width=\textwidth]{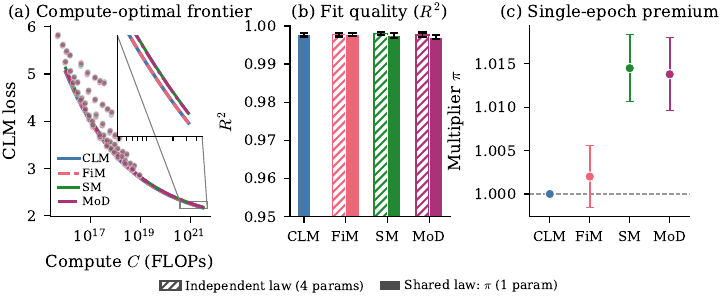}
    \caption{\textbf{In a single epoch, denoising adds only a small constant overhead.} \textbf{(a)}~Single-epoch validation loss versus training compute and fitted compute-optimal frontiers. \textbf{(b)}~Single-epoch fit quality ($R^2 \pm 1$ SE) of an independent four-parameter Chinchilla fit versus rescaling CLM's $H(N, U_D, 0)$ by a single multiplier $\pi$. \textbf{(c)}~Fitted single-epoch multiplier $\pi$ ($\pm 1$ SE).}
    \label{fig:single_epoch_scaling}
\end{figure}

\label{sec:results_single_epoch}
\para{In a single epoch, denoising adds only a small overhead.} We first examine single-epoch training, where Equation~\ref{eq:pi_rho_law} reduces to $L(N, U_D, 0) = E + \pi\,H(N, U_D, 0)$. In Figure~\ref{fig:single_epoch_scaling}a, we plot the validation loss of all single-epoch runs against training compute, along with each objective's compute-optimal frontier from an independent Chinchilla fit. All four objectives follow nearly the same curve, with the denoising objectives sitting just slightly above CLM with similar fitted exponents (Appendix~\ref{app:objective_independent}). Consequently, fixing CLM's $H(N, U_D, 0)$ and fitting only the single multiplier $\pi$ achieves similar fit quality to an independent four-parameter Chinchilla law per objective (Figure~\ref{fig:single_epoch_scaling}b). The fitted multiplier $\pi$ (Figure~\ref{fig:single_epoch_scaling}c) shows that diverting half of the training sequences from CLM adds only about \premiumSM\% to CLM's reducible loss for SM ($\pi = \piSM$) and MoD ($\pi = \piMoD$), and adds no measurable overhead for FIM ($\pi = \piFIM$).

\begin{figure}[t]
    \centering
    \includegraphics[width=\textwidth]{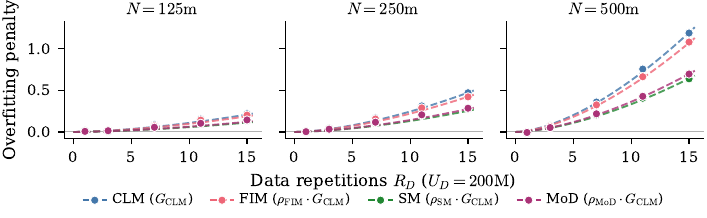}
    \caption{\textbf{Under repetition, denoising reduces the overfitting penalty by a constant factor.} Points show each multi-epoch run's empirical overfitting penalty---its measured validation loss minus the single-epoch Chinchilla prediction $E + \pi\,H(N, U_D, R_D)$. Dashed curves show CLM's penalty function rescaled by a single scalar per objective, $\rho_{\text{obj}} \cdot G_{\mathrm{CLM}}(N, U_D, R_D)$.}
    \label{fig:penalty_collapse}
\end{figure}

\label{sec:results_repeated}
\para{Under repetition, denoising reduces the overfitting penalty by a constant factor.} We now turn to multi-epoch training ($R_D > 0$), where the overfitting penalty $G(N, U_D, R_D)$ is active. Since our single-epoch fits already determine each objective's Chinchilla term $E + \pi\,H(N, U_D, R_D)$, we can measure the overfitting penalty of any multi-epoch run directly. We define the empirical penalty as the gap between the run's measured validation loss and this Chinchilla prediction, i.e., the loss predicted if all $U_D(1 + R_D)$ training tokens had been unique. Figure~\ref{fig:penalty_collapse} plots these empirical penalties against the number of repetitions $R_D$ for three model sizes (125M, 250M, and 500M parameters at $U_D = 200$M unique tokens). Even before fitting a parametric penalty, the points show that SM and MoD accumulate substantially less overfitting than CLM as repetitions grow. Moreover, all four objectives follow a similar trajectory shape, with similar fitted penalty exponents ($\delta$, $\kappa$, and $\gamma$) when Equation~\ref{eq:additive_law} is fit independently for each objective (Appendix~\ref{app:objective_independent}). Accordingly, rescaling CLM's penalty $G(\cdot)$ by a single multiplier $\rho$ per objective (dashed curves in Figure~\ref{fig:penalty_collapse}) closely tracks each objective's empirical penalty across model sizes and repetition counts.

\begin{figure}[t]
    \centering
    \includegraphics[width=\textwidth]{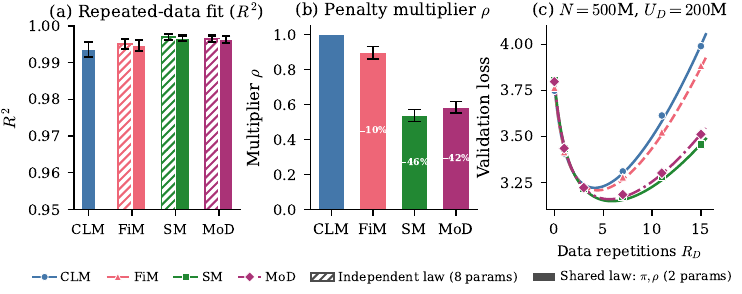}
    \caption{\textbf{Span-corruption objectives roughly halve the overfitting penalty.} \textbf{(a)}~Repeated-data fit quality ($R^2 \pm 1$ SE) of an independent eight-parameter law versus the shared two-parameter law. \textbf{(b)}~Fitted penalty multiplier $\rho$ at 50\% denoising ($\pm 1$ SE). \textbf{(c)}~Validation loss versus repetitions for a 500M model on 200M unique tokens alongside the shared law.}
    \label{fig:repetition_fit}
\end{figure}

\para{Fitting two parameters per objective matches independent eight-parameter fits.} Across the full repeated-data sweep, locking CLM's scaling law and fitting only $(\pi, \rho)$ per objective achieves similar fit quality to fitting all eight parameters of Equation~\ref{eq:additive_law} ($A, \alpha, B, \beta, P, \delta, \kappa, \gamma$) independently for each objective (Figure~\ref{fig:repetition_fit}a, Table~\ref{tab:objective_law}). This holds for every objective on both single-epoch and repeated-data runs. Denoising objectives therefore do not alter the fundamental scaling exponents of model size, dataset size, or repetition. They only shift the scalar factors $\pi$ and $\rho$.

\para{Multi-span corruption halves the overfitting penalty.} Comparing the fitted penalty multipliers (Figure~\ref{fig:repetition_fit}b), Span Masking and MoD cut CLM's overfitting penalty nearly in half ($\rho = \rhoSM$ and $\rhoMoD$), and their fitted trajectories separate cleanly below CLM's as repetitions grow (Figure~\ref{fig:repetition_fit}c). Notably, FIM---the one objective commonly mixed into modern pretraining to support infilling~\citep{bavarian2022efficient}---reduces the overfitting penalty by only \penaltyCutFIM\% ($\rho = \rhoFIM$), and its benefit in data-constrained regimes is limited. We find that meaningfully reducing overfitting requires masking multiple spans per sequence, as in the SM and MoD objectives.

\section{Denoising Objectives Overtake CLM Under Repetition}
\label{sec:results_pretraining}

\begin{figure}[t]
    \centering
    \includegraphics[width=\textwidth]{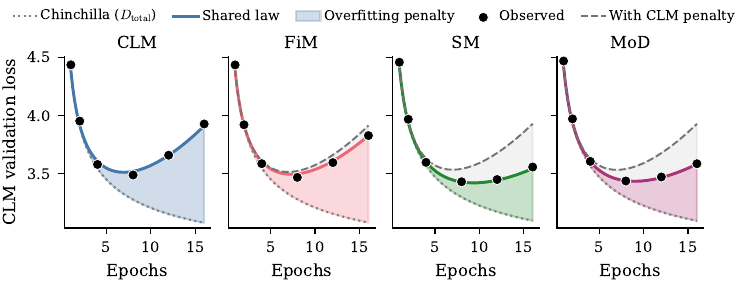}
    \caption{\textbf{Denoising trades a small single-epoch overhead for a much smaller overfitting penalty.} Validation loss decomposition for a 250M model on 100M unique tokens into the single-epoch Chinchilla term (dotted) and overfitting penalty (shaded; gray dashed adds CLM's penalty for comparison).}
    \label{fig:loss_decomposition}
\end{figure}

Because denoising objectives add only a small single-epoch overhead ($\pi \approx \piSM$) while cutting the overfitting penalty nearly in half ($\rho \approx \rhoSM\text{--}\rhoMoD$), they allow a model to extract more value from a fixed pool of unique tokens before overfitting sets in. Figure~\ref{fig:loss_decomposition} illustrates how this trade-off governs the optimal training duration for a 250M-parameter model on $U_D = 100$M unique tokens. As the dataset is repeated, the Chinchilla term $E + \pi\,H(N, U_D, R_D)$ continues to fall (dotted curves), while the overfitting penalty $\rho\,G(N, U_D, R_D)$ grows superlinearly (shaded regions), producing a U-shaped validation loss curve with a well-defined minimum. For CLM, the steep penalty causes validation loss to turn upward after just a handful of epochs. For Span Masking and MoD, the penalty grows much more slowly, so their loss continues to improve for additional epochs and reaches a lower minimum. FIM's penalty is only slightly smaller than CLM's, so its curve and minimum closely track CLM's.

\subsection{Prescriptive validation}
\label{sec:results_overtake}

We validate our scaling law's predictions on six validation (model size, unique token) configurations. For each configuration and objective, we train for the integer number of epochs that minimizes our shared scaling law (Equation~\ref{eq:pi_rho_law}). We additionally train CLM for the \emph{maximum} epoch count assigned to any objective in each configuration (CLM$^\dagger$), to test whether extending CLM training closes the gap. We report CLM validation perplexity (Ppl) at the end of training on held-out FineWeb examples.

\begin{table}[t]
\centering
\caption{\textbf{Prescriptive validation across training objectives.} Final validation perplexity (Ppl) when training for the integer epoch count (Ep) that minimizes our proposed scaling law (Equation~\ref{eq:pi_rho_law}). \textcolor{mygray}{CLM$^\dagger$} trains CLM for the maximum prescribed duration in each configuration.}
\label{tab:objective_validation}

\resizebox{\textwidth}{!}{\begin{tabular}{lrrrrrrrrrrrr}
\toprule
& \multicolumn{6}{c}{200M Tokens} & \multicolumn{6}{c}{400M Tokens} \\
\cmidrule(lr){2-7} \cmidrule(lr){8-13}
& \multicolumn{2}{c}{500M} & \multicolumn{2}{c}{750M} & \multicolumn{2}{c}{1B} & \multicolumn{2}{c}{500M} & \multicolumn{2}{c}{750M} & \multicolumn{2}{c}{1B} \\
\cmidrule(lr){2-3} \cmidrule(lr){4-5} \cmidrule(lr){6-7} \cmidrule(lr){8-9} \cmidrule(lr){10-11} \cmidrule(lr){12-13}
Objective & Ep & Ppl & Ep & Ppl & Ep & Ppl & Ep & Ppl & Ep & Ppl & Ep & Ppl \\
\midrule
CLM & 5 & 24.72 & 4 & 24.26 & 3 & 24.45 & 6 & 20.05 & 4 & 19.72 & 4 & 19.35 \\
\textcolor{mygray}{CLM$^\dagger$} & \textcolor{mygray}{7} & \textcolor{mygray}{26.05} & \textcolor{mygray}{5} & \textcolor{mygray}{24.68} & \textcolor{mygray}{4} & \textcolor{mygray}{23.97} & \textcolor{mygray}{8} & \textcolor{mygray}{20.51} & \textcolor{mygray}{6} & \textcolor{mygray}{20.08} & \textcolor{mygray}{5} & \textcolor{mygray}{19.69} \\
FIM & 5 & 24.62 & 4 & 24.11 & 3 & 24.38 & 6 & 19.87 & 5 & 19.41 & 4 & 19.16 \\
MoD & 7 & 23.90 & 5 & 23.42 & 4 & 23.30 & 8 & 19.25 & 6 & 18.88 & 4 & 18.94 \\
SM & 7 & \textbf{23.69} & 5 & \textbf{23.35} & 4 & \textbf{23.22} & 8 & \textbf{19.12} & 6 & \textbf{18.77} & 5 & \textbf{18.58} \\
\bottomrule
\end{tabular}}
\end{table}

Table~\ref{tab:objective_validation} shows that Span Masking and MoD consistently outperform all CLM baselines across all six configurations, with Span Masking performing best throughout. Consistent with its small penalty reduction ($\rho = \rhoFIM$), FIM trains for similar durations as CLM and yields only minor gains. Extending CLM training to the denoising objectives' longer durations (CLM$^\dagger$) generally degrades perplexity, confirming that our scaling law captures when additional repetition begins to hurt and that simply training CLM for longer cannot close the gap.

\section{Scaling with the denoising fraction}
\label{sec:scaling_mixture}

Our recipes so far denoise half of the sequences in each batch, but this fraction controls the trade-off between the two multipliers in Equation~\ref{eq:pi_rho_law}: denoising more sequences should suppress more overfitting, at the cost of diverting more training from next-token prediction. To quantify this trade-off, we vary the denoising fraction $q \in [0, 1]$, where $q$ is the share of sequences in each batch trained with denoising ($q = 0$ recovers pure CLM). We repeat the full SM and MoD scaling sweeps at $q = 0.25$ and $q = 0.75$ (Appendix~\ref{app:mixing_ratio}). We find that both multipliers vary smoothly with $q$: the single-epoch overhead $\pi(q)$ grows linearly, while the overfitting multiplier $\rho(q)$ decays exponentially:
\begin{equation}
    L(N, U_D, R_D, q) = E
    + \textcolor{mixturepremium}{\underbrace{(1 + cq)}_{\pi(q)}}\, H(N, U_D, R_D)
    + \textcolor{mixturesuppression}{\underbrace{e^{-aq}}_{\rho(q)}}\, G(N, U_D, R_D),
    \label{eq:mixture_law}
\end{equation}
where $H(N, U_D, R_D)$ and $G(N, U_D, R_D)$ are CLM's fitted functions from Equation~\ref{eq:additive_law}. Here, $c$ is the linear rate at which diverting training from CLM increases single-epoch reducible loss, and $a$ is the exponential rate at which denoising suppresses the overfitting penalty (each increment of $q$ removes a constant fraction of the remaining penalty). We fit $c$ on single-epoch runs and $a$ across all runs, holding the CLM law fixed (Table~\ref{tab:fraction_law}).

\begin{figure}[t]
    \centering
    \includegraphics[width=\textwidth]{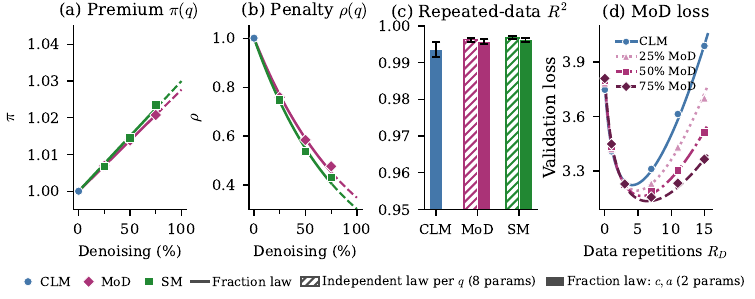}
    \caption{\textbf{A two-parameter extension describes every denoising fraction.} \textbf{(a, b)}~Per-fraction multipliers $\pi_q$ and $\rho_q$ (points) alongside the fitted $\pi(q) = 1 + cq$ and $\rho(q) = e^{-aq}$ curves (dashed beyond 75\%). \textbf{(c)}~Repeated-data fit quality ($R^2 \pm 1$ SE) of an independent eight-parameter law per fraction versus the two-parameter extension (Equation~\ref{eq:mixture_law}). \textbf{(d)}~Validation loss versus repetitions for MoD on a 500M model trained on 200M unique tokens alongside Equation~\ref{eq:mixture_law}.}
    \label{fig:fraction_fit}
\end{figure}

\para{Increasing the denoising fraction further suppresses overfitting.} Figures~\ref{fig:fraction_fit}a and~\ref{fig:fraction_fit}b plot the multipliers $\pi_q$ and $\rho_q$ fit separately at each fraction $q \in \{0.25, 0.50, 0.75\}$ ( Table~\ref{tab:fraction_per_q}) alongside the curves $\pi(q) = 1 + cq$ and $\rho(q) = e^{-aq}$ from Equation~\ref{eq:mixture_law}. Both multipliers move monotonically with $q$: the single-epoch overhead rises slowly to just $2.1\text{--}2.4\%$ of CLM's reducible loss at $q = 0.75$ (Figure~\ref{fig:fraction_fit}a), whereas the overfitting multiplier falls steeply from $\rho \approx 0.75$ at $q = 0.25$ to $\rho = \rhoThreeQuarterSM\text{--}\rhoThreeQuarterMoD$ at $q = 0.75$, cutting CLM's penalty by more than half (Figure~\ref{fig:fraction_fit}b). Across all repeated-data runs, this two-parameter extension $(c, a)$ achieves nearly the same fit quality as an independent eight-parameter law at each fraction (Figure~\ref{fig:fraction_fit}c).

Because $G(\cdot)$ grows with repetitions as $R_D^{\delta}$, the suppression $e^{-aq}$ lets a fixed dataset be repeated $e^{aq/\delta}$ times as often for the same overfitting cost: about $\effRepThreeQuarterMoD\times$ (MoD) and $\effRepThreeQuarterSM\times$ (SM) at $q = 0.75$. Meanwhile, every repeated token still contributes fully to $H(\cdot)$, so denoising reduces the cost of repetition without reducing its benefit. Together, the two trends imply that lower denoising fractions are slightly better at low repetition, while higher fractions win by widening margins as repetition grows (Figure~\ref{fig:fraction_fit}d).

\begin{figure}[t]
    \centering
    \includegraphics[width=\textwidth]{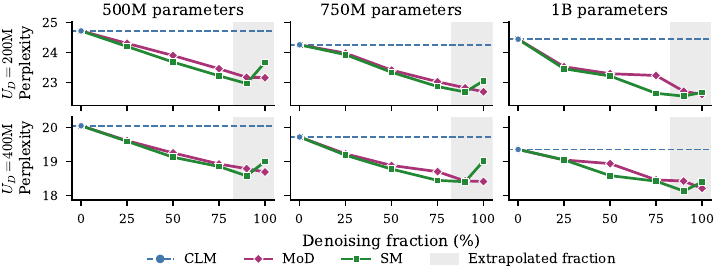}
    \caption{\textbf{Validation perplexity falls with the denoising fraction up to 90\% across all six configurations.} Final validation perplexity when training for the epoch count that minimizes our fitted scaling law (Equation~\ref{eq:mixture_law}; shaded: extrapolated beyond the $q \le 75\%$ fit; exact values in Table~\ref{tab:fraction_validation}).}
    \label{fig:fraction_validation}
\end{figure}

\para{Prescriptive validation.} On the six validation configurations of Section~\ref{sec:results_overtake}, we train each denoising fraction for the number of epochs that minimizes Equation~\ref{eq:mixture_law}. In Figure~\ref{fig:fraction_validation}, we find that across the fitted range ($q \le 0.75$), higher denoising fractions prescribe longer training horizons (Table~\ref{tab:fraction_validation} in Appendix~\ref{app:mixing_ratio}) and yield monotonically lower validation perplexity across settings. To test how far this trend extends, we also train at $q = 0.90$ and $q = 1.0$, using epoch counts extrapolated from the law beyond its fitted range. Both SM and MoD continue to improve at $q = 0.90$, with 90\% SM achieving the lowest perplexity across all configurations. At $q = 1.0$, where every training sequence is corrupted, SM degrades, likely because the model never trains on standard next-token prediction over uninterrupted text. Surprisingly, MoD continues to improve even at $q = 1.0$ in every configuration. We hypothesize that its long-span denoisers retain enough uninterrupted text to preserve standard next-token prediction, which SM's short masks do not.

\section{Denoising complements weight decay}
\label{sec:results_weight_decay}

Weight decay is another way to reduce overfitting on repeated data: \citet{kim2026pretraining} report that the best weight decay under data constraints can be an order of magnitude larger than standard settings, and \citet{companion_scaling_law} show that strong weight decay substantially lowers the overfitting penalty. This raises the question of whether denoising offers any benefit beyond well-tuned weight decay. 

\para{Setup.} We take four data-constrained configurations (125M and 250M parameters, 100M and 200M unique tokens) and compare the best final validation perplexity attainable by each of three recipes against CLM at the standard weight decay $\lambda = 0.1$: (i) CLM with tuned weight decay, $\lambda \in [0.1, 3]$; (ii) SM and MoD with a tuned denoising fraction, $q \in [0, 1]$, at $\lambda = 0.1$; and (iii) SM and MoD with $q$ and $\lambda \in [0.1, 1]$ tuned jointly. For every recipe, including the baseline, we also tune the number of passes over the data (up to 32). For tuning parameters we perform a coarse grid search followed by Bayesian optimization (see Appendix~\ref{app:tuning_sweep}).

\begin{figure}[t]
    \centering
    \includegraphics[width=\textwidth]{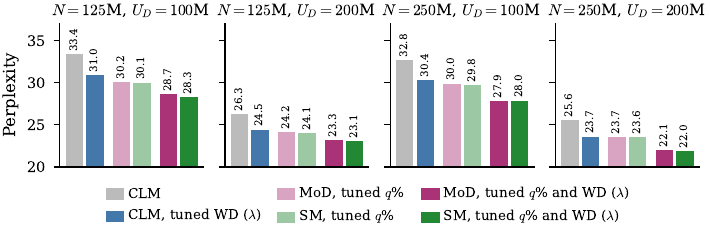}
    \caption{\textbf{Denoising and weight decay give complementary gains.} Best final validation perplexity achieved by tuning weight decay $\lambda$, the denoising fraction $q$, or both jointly over up to 32 passes (exact values in Table~\ref{tab:decay_tuned_measured}).}
    \label{fig:decay_tuned_measured}
    \vspace{-1em}
\end{figure}

\para{The gains stack.} Relative to CLM at $\lambda = 0.1$, tuning both parameters together nearly doubles the perplexity reduction of tuning weight decay alone (Figure~\ref{fig:decay_tuned_measured}). On its own, tuning the denoising fraction is at least as effective as tuning weight decay: both SM and MoD match or beat CLM with tuned weight decay in every configuration. The best combined recipes pair strong weight decay ($0.4 \leq \lambda \leq 1$) with near-pure denoising, MoD at 100\% and SM at 90\%, consistent with Section~\ref{sec:scaling_mixture}.

\section{Downstream gains under domain repetition}
\label{sec:results_downstream}

The preceding sections measured overfitting through validation perplexity on generic web text. In practice, repetition is most aggressive for specialized domains, where high-quality data is scarce relative to its value. Such data is typically repeated in one of two ways: \emph{upsampling} a domain corpus within a larger pretraining mixture, or \emph{midtraining} a pretrained base model for multiple passes over a small curated mixture. We test whether the repetition advantage of denoising carries over to downstream performance in both settings, using mathematical reasoning as a testbed and evaluating on GSM8k~\citep{cobbe2021gsm8k}.

\subsection{Pretraining with an upsampled math corpus}
\label{sec:results_upsample}

\para{Setup.} We pretrain 125M models from scratch on 800M unique tokens of FineWeb~\citep{penedo2024fineweb} combined with $k$ copies of a 25M-token pool of TinyGSM~\citep{liu2023tinygsm}, a synthetic dataset of GSM8k-style grade-school math problems paired with Python solutions. We compare CLM against the two multi-span objectives that substantially reduce overfitting (SM and MoD at $q = 0.5$), sweeping the upsampling factor $k$ and keeping all other hyperparameters identical to our pretraining sweep. We evaluate zero-shot GSM8k accuracy using pass@1, maj@5, and maj@10 (Appendix~\ref{app:gsm8k_eval}).

\begin{figure}[t]
    \centering
    \includegraphics[width=\textwidth]{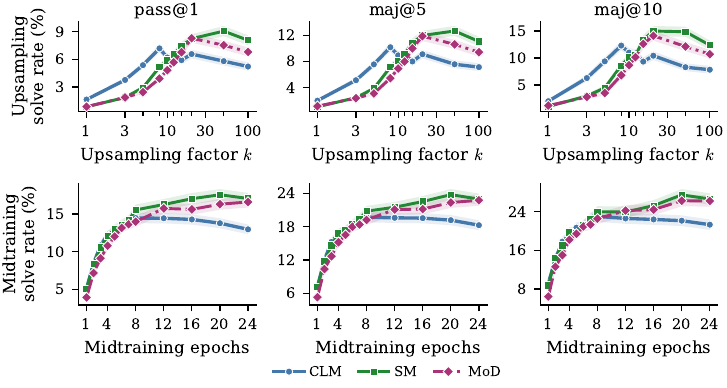}
    \caption{\textbf{Denoising objectives sustain GSM8k gains when math data is repeated.} GSM8k solve rate for 125M models ($\pm 1$ SE shaded). \textbf{Top:}~pretraining on FineWeb with TinyGSM upsampled $k$ times. \textbf{Bottom:}~midtraining for multiple epochs on a FineWeb+TinyGSM mixture.}
    \label{fig:downstream}
    \vspace{-1em}
\end{figure}

\para{Denoising objectives sustain math gains under aggressive upsampling.} Figure~\ref{fig:downstream} (top) shows the sweep. At low upsampling factors, all three objectives improve monotonically with $k$ as more math signal enters the pretraining mix. As repetition increases, however, the objectives separate sharply: pure CLM peaks at $k \approx 8$ and then degrades steadily as it overfits to the repeated math subset. By contrast, SM and MoD continue to improve well past CLM's peak, continuing to improve up through $k \in [20, 50]$. The trends illustrated by our scaling law on validation loss thus extend to downstream task accuracy when a scarce domain is upsampled during pretraining.

\subsection{Midtraining on a repeated domain mixture}
\label{sec:results_midtraining}

\para{Setup.} Each run resumes from a 125M checkpoint pretrained for one epoch on 6B unique FineWeb tokens with the \emph{same} objective used for midtraining. Midtraining draws on a fixed pool of 100M unique tokens (50M of FineWeb and 50M of TinyGSM), repeated for 1 to 24 epochs with the objective applied to the entire mixture, and is evaluated on GSM8k under the same protocol.

\para{Denoising objectives extend the useful midtraining horizon.} Figure~\ref{fig:downstream} (bottom) shows the sweep. Over the first few passes, CLM matches or leads the denoising objectives. As the mixture is repeated further, however, CLM plateaus after about eight epochs and then declines, while SM and MoD keep improving through 20 or more epochs and achieve higher peak performance across all metrics. FIM, consistent with its small penalty reduction ($\rho = \rhoFIM$), tracks CLM closely (Appendix~\ref{app:midtraining_extra}). To verify that this advantage transfers to an off-the-shelf model and a realistic multi-domain mixture, we also replicate our midtraining sweep on the public OLMo-2-1B checkpoint~\citep{olmo20242} using its Dolmino mixture with the MoD objective. MoD again tolerates more passes and reaches a higher peak GSM8k accuracy than CLM under data-constrained budgets (Appendix~\ref{app:olmo}).

\section{Discussion and conclusion}
\label{sec:discussion}
\label{sec:conclusion}

\para{Limitations.} Our pretraining scaling sweeps only span models up to 1B parameters and 16 epochs of repetition. Verifying whether the same scaling trends hold at larger scales is important future work. In addition, our downstream evaluations focus on mathematical reasoning; extending this analysis to other data-constrained domains such as code or low-resource languages is a natural next step.

\para{Conclusion.} We revisit the choice of pretraining objective in data-constrained regimes, where compute outpaces unique data and training must reuse scarce tokens. We find that supplementing CLM with denoising objectives preserves its strong scaling behavior while substantially reducing overfitting. Multi-span denoising (SM and MoD) cuts overfitting nearly in half, letting models train for more epochs on a fixed dataset and reach lower validation loss than CLM alone. These gains stack with tuned weight decay and carry over to downstream mathematical reasoning when a domain corpus is repeated during pretraining or midtraining. More broadly, our results suggest that the best pretraining objective depends on the data regime. CLM is highly effective when every token is unique. However, when data becomes the binding constraint, supplementing it with denoising is a simple way to extend the value of limited data.

\section*{Acknowledgments}

JL is supported by a Google PhD Fellowship.
This work is supported by AI-MI and NSF Award DMR-2433348, and by NSF Award IIS-2530143. We gratefully acknowledge use of the research computing resources of the Empire AI Consortium, Inc., with support from the State of New York, the Simons Foundation, and the Secunda Family Foundation.

\bibliographystyle{plainnat}
\bibliography{references}

\clearpage

\appendix
\section{Training details}
\label{app:training_details}

\subsection{Architecture}

We adopt the Llama~2 architecture~\citep{touvron2023llama} and tokenizer for all runs. 

\subsection{Model configurations}

Table~\ref{tab:model_configs} lists the model sizes used in the pretraining sweep. The same architectures are reused as initial checkpoints for midtraining (Section~\ref{sec:results_midtraining}).

\begin{table}[t]
\centering
\caption{Model configurations. Total parameters include embeddings.}
\label{tab:model_configs}
\small
\begin{tabular}{lrrrrrrr}
\toprule
Name & $d_\text{model}$ & Layers & Heads & $d_\text{head}$ & $d_\text{ff}$ & Total Params \\
\midrule
15M  & 192   & 6  & 3  & 64  & 768   & 15.87M    \\
25M  & 256   & 8  & 4  & 64  & 1{,}024 & 24.83M    \\
35M  & 320   & 9  & 5  & 64  & 1{,}280 & 35.30M    \\
50M  & 384   & 10 & 6  & 64  & 1{,}536 & 48.25M    \\
125M & 768   & 12 & 12 & 64  & 2{,}048 & 134.26M   \\
250M & 1{,}024 & 14 & 16 & 64  & 2{,}816 & 245.60M   \\
500M & 1{,}280 & 20 & 10 & 128 & 3{,}584 & 488.55M   \\
750M & 1{,}536 & 24 & 12 & 128 & 4{,}096 & 778.16M   \\
1B   & 1{,}792 & 26 & 14 & 128 & 4{,}864 & 1{,}128.98M \\
\bottomrule
\end{tabular}
\end{table}

\subsection{Pretraining hyperparameters}

Table~\ref{tab:hyperparams} summarizes the training hyperparameters shared across all pretraining runs. The learning rate follows a cosine schedule that decays from the peak value to 10\% of peak over the full training duration, with linear warmup over the first 1\% of steps.

\begin{table}[t]
\centering
\caption{Pretraining hyperparameters.}
\label{tab:hyperparams}
\begin{tabular}{ll}
\toprule
Parameter & Value \\
\midrule
Optimizer & AdamW \\
Learning rate & $2 \times 10^{-4}$ \\
$\beta_1, \beta_2$ & 0.9, 0.95 \\
Weight decay & 0.1 \\
Gradient clipping & 1.0 (max norm) \\
LR schedule & Cosine with linear warmup \\
Min LR ratio & 0.1 \\
Warmup ratio & 0.01 \\
Sequence length & 512 \\
Batch size & 128 \\
Mixed precision & bf16 \\
\bottomrule
\end{tabular}
\end{table}

\subsection{Pretraining dataset}

We pretrain on a sample of FineWeb~\citep{penedo2024fineweb}. Documents are packed into fixed-length chunks of 512 tokens with end-of-sequence token separators. Validation loss is computed over a held-out set of 1{,}000 documents; no early stopping is applied. Throughout the paper, the data budgets $U_D$ and $D$ count these 512 raw tokens per sequence; because sentinel insertion slightly lengthens denoised sequences, each sequence contains $512\,\tau_{\text{obj}}$ model tokens on average (Table~\ref{tab:token_multiplier}).

\begin{table}[t]
\centering
\caption{\textbf{Token multiplier per objective.} Every objective packs 512 raw tokens per sequence, but the collator changes the number of tokens the model processes: FIM adds three sentinels, and span masking (SM) and MoD replace $K$ spans with sentinels and append the reconstruction targets ($512 + 2K + 1$ tokens). $\tau_{\text{obj}}$ is the expected model-token count per raw token for a recipe with the given denoising fraction, computed from the span-length distribution. Compute is $C = 6 N D \tau_{\text{obj}}$ with $D$ in raw tokens.}
\label{tab:token_multiplier}
\small
\begin{tabular}{lccc}
\toprule
Objective & Denoising frac. & Tokens per denoised seq. & $\tau_{\text{obj}}$ \\
\midrule
CLM & 0.00 & 512.0 & 1.0000 \\
FIM & 0.50 & 515.0 & 1.0029 \\
SM & 0.50 & 571.9 & 1.0585 \\
25\% MoD & 0.25 & 544.9 & 1.0161 \\
50\% MoD & 0.50 & 544.9 & 1.0321 \\
75\% MoD & 0.75 & 544.9 & 1.0482 \\
\bottomrule
\end{tabular}
\end{table}

\subsection{Midtraining details}

Midtraining starts from objective-matched pretrained checkpoints (one epoch over 6B FineWeb tokens) and continues training on a 50M FineWeb + 50M TinyGSM~\citep{liu2023tinygsm} mixture, with the training objective applied to both halves of the mixture. The midtraining LR uses a fresh cosine schedule decaying from $2 \times 10^{-4}$ to $2 \times 10^{-5}$ over the midtraining duration. All other hyperparameters match Table~\ref{tab:hyperparams}. We sweep midtraining epochs $\in \{1, 2, 3, 4, 5, 6, 7, 8, 12, 16, 20, 24\}$ for our main experiments. Hyperparameters for the OLMo-2-1B midtraining experiments are given in Appendix~\ref{app:olmo}.

\subsection{GSM8k evaluation}
\label{app:gsm8k_eval}

We evaluate on the full 1{,}319-problem GSM8k test set~\citep{cobbe2021gsm8k} in the zero-shot TinyGSM format: each question is placed in the docstring of a Python function stub (\texttt{def simple\_math\_problem() -> int:}), and the model completes the function body. We draw 10 samples per problem at temperature 0.8 with top-$p$ 0.95 and at most 512 new tokens, execute each generated function, and count a sample as correct if its return value matches the reference answer. pass@1 is the fraction of correct samples averaged over problems, and maj@$k$ is the accuracy of a majority vote over $k$ of the 10 samples. Shaded bands show $\pm 1$ standard error across problems.

\subsection{Infrastructure}

Each pretraining and midtraining run uses a single NVIDIA A6000, B200, or B300 GPU, except the OLMo-2-1B midtraining runs, which use two B200 GPUs.

\section{Pretraining sweep grid}
\label{app:sweep_grid}

This appendix details the full pretraining grid. All runs use the Llama~2 architecture trained on FineWeb. The grid spans nine model sizes (15M--1B parameters) and eight unique data budgets (50M--6B tokens), with multi-epoch runs at up to 16 epochs ($R_D \in \{0, 1, 3, 7, 11, 15\}$). Each cell is run for all four training objectives at 50\% denoising (CLM, FIM, SM, MoD), giving 56 single-epoch and 90 repeated runs per objective ($\nRunsObjective$ runs). The denoising-fraction sweep (Appendix~\ref{app:mixing_ratio}) repeats the grid for SM and MoD at 25\% and 75\% denoising, for $\nRunsAll$ runs in total.

\autoref{tab:grid_single} shows the single-epoch grid. Larger models are restricted to smaller budgets due to compute constraints, yielding a banded design.

\begin{table}[t]
    \centering
    \caption{\textbf{Single-epoch grid.} A \checkmark\ indicates a completed run for each of the four objectives (CLM, FIM, SM, MoD). 9 model sizes $\times$ 8 data budgets.}
    \label{tab:grid_single}
    \footnotesize
    \begin{tabular}{l cccccccc}
        \toprule
        Model & 50M & 100M & 200M & 400M & 800M & 1.5B & 3B & 6B \\
        \midrule
        15M  & \checkmark & \checkmark & \checkmark & \checkmark &  &  &  &  \\
        25M  & \checkmark & \checkmark & \checkmark & \checkmark & \checkmark & \checkmark & \checkmark & \checkmark \\
        35M  & \checkmark & \checkmark & \checkmark & \checkmark &  &  &  &  \\
        50M  & \checkmark & \checkmark & \checkmark & \checkmark & \checkmark & \checkmark & \checkmark & \checkmark \\
        125M & \checkmark & \checkmark & \checkmark & \checkmark & \checkmark & \checkmark & \checkmark & \checkmark \\
        250M & \checkmark & \checkmark & \checkmark & \checkmark & \checkmark & \checkmark & \checkmark & \checkmark \\
        500M & \checkmark & \checkmark & \checkmark & \checkmark & \checkmark & \checkmark &  &  \\
        750M & \checkmark & \checkmark & \checkmark & \checkmark & \checkmark &  &  &  \\
        1B   & \checkmark & \checkmark & \checkmark & \checkmark & \checkmark &  &  &  \\
        \bottomrule
    \end{tabular}
\end{table}

\autoref{tab:grid_multi} lists the multi-epoch cells. Epoch counts correspond to repetition levels $R_D = 0, 1, 3, 7, 11, 15$. Each \checkmark\ entry is again run for each of the four objectives.

\begin{table}[t]
\centering
\caption{\textbf{Repeated-data grid.} Each row is a (model, $U_D$) cell and each column an epoch count; a \checkmark\ marks a completed run for every arm (CLM, FIM at 50\% denoising, and SM and MoD at 25, 50 and 75\% denoising).}
\label{tab:grid_multi}
\footnotesize
\begin{tabular}{llcccccc}
\toprule
Model & $U_D$ & 1 & 2 & 4 & 8 & 12 & 16 \\
\midrule
25M & 50M & \checkmark & \checkmark & \checkmark & \checkmark & \checkmark & \checkmark \\
25M & 100M & \checkmark & \checkmark & \checkmark & \checkmark & \checkmark & \checkmark \\
25M & 200M & \checkmark & \checkmark & \checkmark & \checkmark & \checkmark & \checkmark \\
\addlinespace
50M & 50M & \checkmark & \checkmark & \checkmark & \checkmark & \checkmark & \checkmark \\
50M & 100M & \checkmark & \checkmark & \checkmark & \checkmark & \checkmark & \checkmark \\
50M & 200M & \checkmark & \checkmark & \checkmark & \checkmark & \checkmark & \checkmark \\
50M & 400M & \checkmark & \checkmark & \checkmark & \checkmark & \checkmark & \checkmark \\
\addlinespace
125M & 100M & \checkmark & \checkmark & \checkmark & \checkmark & \checkmark & \checkmark \\
125M & 200M & \checkmark & \checkmark & \checkmark & \checkmark & \checkmark & \checkmark \\
125M & 400M & \checkmark & \checkmark & \checkmark & \checkmark & \checkmark & \checkmark \\
125M & 800M & \checkmark & \checkmark & \checkmark & \checkmark & \checkmark & \checkmark \\
\addlinespace
250M & 100M & \checkmark & \checkmark & \checkmark & \checkmark & \checkmark & \checkmark \\
250M & 200M & \checkmark & \checkmark & \checkmark & \checkmark & \checkmark & \checkmark \\
250M & 400M & \checkmark & \checkmark & \checkmark & \checkmark & \checkmark & \checkmark \\
250M & 800M & \checkmark & \checkmark & \checkmark & \checkmark & \checkmark & \checkmark \\
\addlinespace
500M & 100M & \checkmark & \checkmark & \checkmark & \checkmark & \checkmark & \checkmark \\
500M & 200M & \checkmark & \checkmark & \checkmark & \checkmark & \checkmark & \checkmark \\
500M & 400M & \checkmark & \checkmark & \checkmark & \checkmark & \checkmark & \checkmark \\
\bottomrule
\end{tabular}
\end{table}

The denoising-fraction grid is described in Appendix~\ref{app:mixing_ratio}.

\subsection{Tuning sweep}
\label{app:tuning_sweep}

To find the best attainable perplexity for each recipe in Figure~\ref{fig:decay_tuned_measured} and Table~\ref{tab:decay_tuned_measured}, we combine a coarse grid search with Bayesian optimization. We first evaluate a coarse grid over denoising fraction $q \in \{0, 0.25, 0.5, 0.75, 0.9, 1\}$, weight decay $\lambda \in \{0.1, 0.5, 1.0\}$ (plus $\lambda = 3.0$ for CLM), and training duration $E \in \{1, 2, 4, 8, 12, 16\}$ epochs, skipping clearly suboptimal configurations (such as short runs with strong weight decay) and extending configurations that have not yet peaked by 16 epochs to 24 and 32 epochs. Initialized with this grid, we then run sequential Bayesian optimization over $(q, \lambda, E)$ with $E \in [4, 32]$ and $\lambda \in [0.1, 3.0]$ for CLM ($\lambda \in [0.1, 1.0]$ for denoising) until the expected improvement falls below 0.05 perplexity, and report the best observed final validation perplexity for each recipe (Table~\ref{tab:decay_tuned_measured}). Table~\ref{tab:decay_tuned_hparams} lists the denoising fraction, weight decay, and number of epochs of each selected run.

\begin{table}[t]
\centering
\caption{\textbf{Best validation perplexity of each tuning recipe.} Numerical values corresponding to Figure~\ref{fig:decay_tuned_measured} across 125M and 250M models trained on 100M or 200M unique tokens. Bold marks the lowest perplexity in each column.}
\label{tab:decay_tuned_measured}
\footnotesize
\begin{tabular}{lrrrr}
\toprule
& \multicolumn{2}{c}{125M} & \multicolumn{2}{c}{250M} \\
\cmidrule(lr){2-3} \cmidrule(lr){4-5}
Recipe & 100M Tokens & 200M Tokens & 100M Tokens & 200M Tokens \\
\midrule
CLM ($\lambda = 0.1$) & 33.44 & 26.34 & 32.76 & 25.64 \\
\midrule
CLM, tuned $\lambda$ & 30.97 & 24.50 & 30.42 & 23.68 \\
MoD, tuned $q$ & 30.18 & 24.19 & 29.98 & 23.66 \\
SM, tuned $q$ & 30.09 & 24.08 & 29.83 & 23.65 \\
\midrule
MoD, tuned $q$ and $\lambda$ & 28.69 & 23.25 & \textbf{27.91} & 22.12 \\
SM, tuned $q$ and $\lambda$ & \textbf{28.34} & \textbf{23.13} & 27.95 & \textbf{21.97} \\
\bottomrule
\end{tabular}
\end{table}

\begin{table}[t]
\centering
\caption{\textbf{Selected hyperparameters of each tuning recipe.} Denoising fraction $q$, weight decay $\lambda$, and number of epochs $E$ of the run that attains each perplexity in Table~\ref{tab:decay_tuned_measured}. $^\dagger$At the 32-epoch limit of the search.}
\label{tab:decay_tuned_hparams}
\footnotesize
\setlength{\tabcolsep}{3.5pt}
\begin{tabular}{l ccc ccc ccc ccc}
\toprule
& \multicolumn{6}{c}{125M} & \multicolumn{6}{c}{250M} \\
\cmidrule(lr){2-7} \cmidrule(lr){8-13}
 & \multicolumn{3}{c}{100M Tokens} & \multicolumn{3}{c}{200M Tokens} & \multicolumn{3}{c}{100M Tokens} & \multicolumn{3}{c}{200M Tokens} \\
\cmidrule(lr){2-4} \cmidrule(lr){5-7} \cmidrule(lr){8-10} \cmidrule(lr){11-13}
Recipe & $q$ & $\lambda$ & $E$ & $q$ & $\lambda$ & $E$ & $q$ & $\lambda$ & $E$ & $q$ & $\lambda$ & $E$ \\
\midrule
CLM ($\lambda = 0.1$) & 0.00 & 0.1 & 12 & 0.00 & 0.1 & 12 & 0.00 & 0.1 & 8 & 0.00 & 0.1 & 8 \\
\midrule
CLM, tuned $\lambda$ & 0.00 & 0.7 & 14 & 0.00 & 0.5 & 24 & 0.00 & 0.7 & 8 & 0.00 & 0.7 & 12 \\
MoD, tuned $q$ & 1.00 & 0.1 & 16 & 1.00 & 0.1 & 28 & 0.95 & 0.1 & 10 & 1.00 & 0.1 & 14 \\
SM, tuned $q$ & 1.00 & 0.1 & 16 & 0.90 & 0.1 & 32$^\dagger$ & 0.90 & 0.1 & 12 & 0.90 & 0.1 & 16 \\
\midrule
MoD, tuned $q$ and $\lambda$ & 1.00 & 0.5 & 24 & 1.00 & 0.4 & 32$^\dagger$ & 1.00 & 0.8 & 16 & 1.00 & 0.5 & 24 \\
SM, tuned $q$ and $\lambda$ & 0.90 & 0.5 & 24 & 0.90 & 0.5 & 32$^\dagger$ & 0.90 & 1.0 & 16 & 0.90 & 0.5 & 24 \\
\bottomrule
\end{tabular}
\end{table}

\section{Additional midtraining results}
\label{app:midtraining_extra}

\begin{figure}[t]
    \centering
    \includegraphics[width=\textwidth]{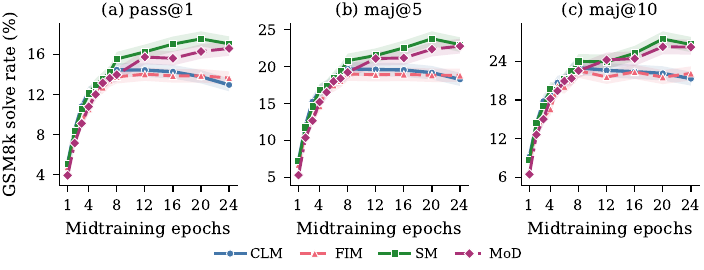}
    \caption{\textbf{Math midtraining at 125M across all four objectives.} Same 125M sweep as Figure~\ref{fig:downstream} (bottom), with FIM included.}
    \label{fig:midtraining_125m}
\end{figure}

\para{All-objective sweep.} Figure~\ref{fig:midtraining_125m} shows the math midtraining sweep across all four objectives (CLM, FIM, SM, and MoD). The multi-span denoising objectives (SM and MoD) overtake CLM with repeated passes over the data, while FIM stays level with it.

\section{Denoising-fraction sweep}
\label{app:mixing_ratio}

Section~\ref{sec:scaling_mixture} varies the denoising fraction $q \in \{0.25, 0.5, 0.75\}$ for MoD and SM across the same single- and multi-epoch grids used in the main sweep (Appendix~\ref{app:sweep_grid}). Table~\ref{tab:fraction_law} reports the fitted parameters of Equation~\ref{eq:mixture_law} alongside two less constrained baselines, and Table~\ref{tab:fraction_per_q} reports separate fits at each fraction $q$. The independently fitted exponents largely overlap the CLM bootstrap intervals, with a modest decrease in $\kappa$ at higher denoising fractions.

\begin{table}[t]
\centering
\caption{\textbf{Fitted parameters of the denoising-fraction scaling law.} Point estimates and 95\% bootstrap confidence intervals for $c$ and $a$ in Equation~\ref{eq:mixture_law}, fit across $q \in \{0.25, 0.5, 0.75\}$. The middle columns compare the parametric predictions at $q = 0.5$ against direct per-objective fits ($\pi, \rho$ from Table~\ref{tab:objective_law}). The right columns compare $R^2$ across all $q > 0$ runs against fitting separate $(\pi_q, \rho_q)$ pairs (6 parameters) or full 8-parameter laws (24 parameters) per fraction.}
\label{tab:fraction_law}
\footnotesize
\resizebox{\textwidth}{!}{\begin{tabular}{lccccccc}
\toprule
& & & \multicolumn{2}{c}{at $q = 0.5$: law / direct} & \multicolumn{3}{c}{$R^2$, all runs with $q > 0$} \\
\cmidrule(lr){4-5} \cmidrule(lr){6-8}
Family & $c$ & $a$ & $\pi$ & $\rho$ & 8 params per $q$ & $\pi_q, \rho_q$ & $c, a$ \\
\midrule
MoD & $0.028$ {\scriptsize $[0.019, 0.041]$} & $1.05$ {\scriptsize $[0.88, 1.22]$} & $1.014$ / $1.014$ & $0.59$ / $0.58$ & 0.9975 & 0.9970 & 0.9970 \\
SM & $0.030$ {\scriptsize $[0.022, 0.045]$} & $1.20$ {\scriptsize $[1.02, 1.38]$} & $1.015$ / $1.015$ & $0.55$ / $0.54$ & 0.9979 & 0.9974 & 0.9974 \\
\bottomrule
\end{tabular}}
\end{table}

\begin{table}[t]
\centering
\caption{\textbf{Per-fraction scaling law fits.} Left: $\pi_q$ and $\rho_q$ fit independently at each denoising fraction $q$ using the shared CLM exponents (Equation~\ref{eq:pi_rho_law}). Right: scaling exponents from fitting all eight parameters of Equation~\ref{eq:additive_law} independently at each fraction (with 95\% bootstrap confidence intervals).}
\label{tab:fraction_per_q}
\footnotesize
\resizebox{\textwidth}{!}{\begin{tabular}{llccccccc}
\toprule
& & \multicolumn{2}{c}{Locked CLM law} & \multicolumn{5}{c}{Independent 8-parameter law} \\
\cmidrule(lr){3-4} \cmidrule(lr){5-9}
Family & $q$ & $\pi_q$ & $\rho_q$ & $\alpha$ & $\beta$ & $\delta$ & $\kappa$ & $\gamma$ \\
\midrule
CLM & $0$ & $1$ & $1$ & $0.286$ {\scriptsize $[0.266, 0.316]$} & $0.426$ {\scriptsize $[0.397, 0.447]$} & $1.613$ {\scriptsize $[1.439, 1.929]$} & $1.348$ {\scriptsize $[1.199, 1.457]$} & $0.611$ {\scriptsize $[0.494, 0.721]$} \\
\midrule
MoD & $0.25$ & $1.007$ {\scriptsize $[1.001, 1.016]$} & $0.76$ {\scriptsize $[0.69, 0.82]$} & $0.283$ {\scriptsize $[0.262, 0.314]$} & $0.424$ {\scriptsize $[0.393, 0.439]$} & $1.733$ {\scriptsize $[1.389, 1.976]$} & $1.338$ {\scriptsize $[1.165, 1.423]$} & $0.621$ {\scriptsize $[0.499, 0.720]$} \\
MoD & $0.5$ & $1.014$ {\scriptsize $[1.007, 1.023]$} & $0.58$ {\scriptsize $[0.53, 0.64]$} & $0.288$ {\scriptsize $[0.268, 0.317]$} & $0.414$ {\scriptsize $[0.384, 0.436]$} & $1.644$ {\scriptsize $[1.395, 1.934]$} & $1.288$ {\scriptsize $[1.099, 1.354]$} & $0.591$ {\scriptsize $[0.449, 0.681]$} \\
MoD & $0.75$ & $1.021$ {\scriptsize $[1.014, 1.030]$} & $0.48$ {\scriptsize $[0.41, 0.53]$} & $0.279$ {\scriptsize $[0.259, 0.308]$} & $0.417$ {\scriptsize $[0.390, 0.439]$} & $1.643$ {\scriptsize $[1.276, 1.972]$} & $1.202$ {\scriptsize $[1.010, 1.309]$} & $0.615$ {\scriptsize $[0.476, 0.802]$} \\
\midrule
SM & $0.25$ & $1.007$ {\scriptsize $[1.002, 1.016]$} & $0.75$ {\scriptsize $[0.66, 0.80]$} & $0.281$ {\scriptsize $[0.262, 0.311]$} & $0.424$ {\scriptsize $[0.396, 0.442]$} & $1.703$ {\scriptsize $[1.365, 1.951]$} & $1.301$ {\scriptsize $[1.127, 1.395]$} & $0.626$ {\scriptsize $[0.508, 0.754]$} \\
SM & $0.5$ & $1.015$ {\scriptsize $[1.009, 1.024]$} & $0.54$ {\scriptsize $[0.48, 0.62]$} & $0.290$ {\scriptsize $[0.265, 0.318]$} & $0.413$ {\scriptsize $[0.389, 0.434]$} & $1.696$ {\scriptsize $[1.304, 1.894]$} & $1.242$ {\scriptsize $[1.058, 1.340]$} & $0.596$ {\scriptsize $[0.423, 0.677]$} \\
SM & $0.75$ & $1.024$ {\scriptsize $[1.017, 1.033]$} & $0.43$ {\scriptsize $[0.36, 0.49]$} & $0.284$ {\scriptsize $[0.259, 0.315]$} & $0.415$ {\scriptsize $[0.386, 0.438]$} & $1.560$ {\scriptsize $[1.213, 1.860]$} & $1.171$ {\scriptsize $[0.982, 1.302]$} & $0.557$ {\scriptsize $[0.395, 0.736]$} \\
\bottomrule
\end{tabular}}
\end{table}

\begin{figure}[t]
    \centering
    \includegraphics[width=\textwidth]{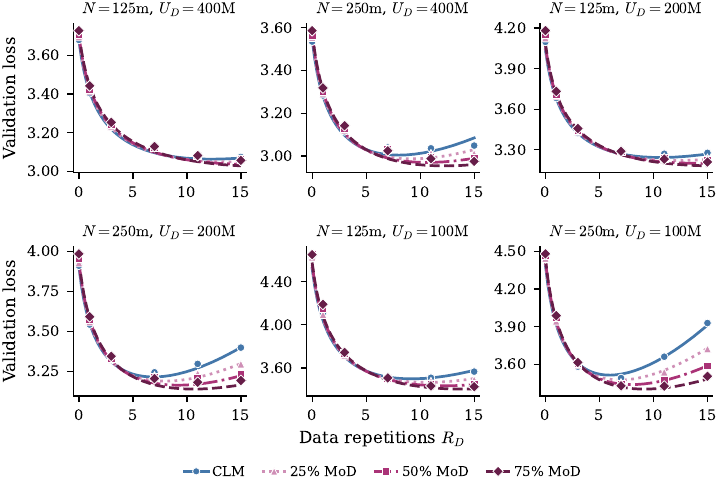}
    \caption{\textbf{Validation loss across six cells of the MoD denoising-fraction sweep.} Points are measured runs; curves are the fitted fraction scaling law (Equation~\ref{eq:mixture_law}). Cells are ordered by data constraint $N/U_D$, least constrained first. Lower denoising fractions are better at low repetition and higher fractions at high repetition, with the crossover arriving earlier for larger models and smaller unique-token budgets.}
    \label{fig:mixing_ratio_all}
\end{figure}

Figure~\ref{fig:mixing_ratio_all} compares the measured MoD validation losses against the fitted fraction scaling law (Equation~\ref{eq:mixture_law}) across six $(N, U_D)$ configurations. Table~\ref{tab:fraction_validation} reports the prescribed epochs and final validation perplexities for the extrapolation experiments in Figure~\ref{fig:fraction_validation}.

\begin{table}[t]
\centering
\caption{\textbf{Prescriptive validation across denoising fractions.} Prescribed training epochs ($\text{Ep}$, minimizing Equation~\ref{eq:mixture_law}) and final CLM validation perplexity ($\text{Ppl}$) for each configuration shown in Figure~\ref{fig:fraction_validation}. Bold marks the lowest perplexity in each column.}
\label{tab:fraction_validation}
\footnotesize
\resizebox{\textwidth}{!}{\begin{tabular}{lrrrrrrrrrrrr}
\toprule
& \multicolumn{6}{c}{200M Tokens} & \multicolumn{6}{c}{400M Tokens} \\
\cmidrule(lr){2-7} \cmidrule(lr){8-13}
& \multicolumn{2}{c}{500M} & \multicolumn{2}{c}{750M} & \multicolumn{2}{c}{1B} & \multicolumn{2}{c}{500M} & \multicolumn{2}{c}{750M} & \multicolumn{2}{c}{1B} \\
\cmidrule(lr){2-3} \cmidrule(lr){4-5} \cmidrule(lr){6-7} \cmidrule(lr){8-9} \cmidrule(lr){10-11} \cmidrule(lr){12-13}
Recipe & Ep & Ppl & Ep & Ppl & Ep & Ppl & Ep & Ppl & Ep & Ppl & Ep & Ppl \\
\midrule
CLM & 5 & 24.72 & 4 & 24.26 & 3 & 24.45 & 6 & 20.05 & 4 & 19.72 & 4 & 19.35 \\
\midrule
25\% MoD & 6 & 24.31 & 4 & 23.98 & 4 & 23.53 & 7 & 19.61 & 5 & 19.22 & 4 & 19.04 \\
50\% MoD & 7 & 23.90 & 5 & 23.42 & 4 & 23.30 & 8 & 19.25 & 6 & 18.88 & 4 & 18.94 \\
75\% MoD & 7 & 23.46 & 6 & 23.03 & 4 & 23.24 & 9 & 18.92 & 6 & 18.70 & 5 & 18.46 \\
90\% MoD & 8 & 23.18 & 6 & 22.83 & 5 & 22.72 & 9 & 18.79 & 7 & 18.43 & 5 & 18.42 \\
100\% MoD & 9 & 23.17 & 6 & 22.70 & 5 & 22.61 & 10 & 18.69 & 7 & 18.41 & 6 & 18.21 \\
\midrule
25\% SM & 6 & 24.20 & 4 & 23.93 & 4 & 23.46 & 7 & 19.59 & 5 & 19.18 & 4 & 19.05 \\
50\% SM & 7 & 23.69 & 5 & 23.35 & 4 & 23.22 & 8 & 19.12 & 6 & 18.77 & 5 & 18.58 \\
75\% SM & 8 & 23.23 & 6 & 22.87 & 5 & 22.65 & 9 & 18.85 & 7 & 18.44 & 5 & 18.42 \\
90\% SM & 9 & \textbf{22.97} & 6 & \textbf{22.69} & 5 & \textbf{22.56} & 10 & \textbf{18.58} & 7 & \textbf{18.40} & 6 & \textbf{18.13} \\
100\% SM & 9 & 23.68 & 7 & 23.06 & 5 & 22.68 & 10 & 19.00 & 8 & 19.02 & 6 & 18.39 \\
\bottomrule
\end{tabular}}
\end{table}

\section{Midtraining OLMo-2-1B on a realistic mixture}
\label{app:olmo}

To test whether our midtraining findings transfer to an off-the-shelf model and a standard multi-domain mixture, we midtrain the public \texttt{OLMo-2-0425-1B} stage-1 checkpoint~\citep{olmo20242} (taken prior to its own midtraining stage) on the Dolmino mixture following the OLMo-2 midtraining recipe. We sample fixed pools of $250$M and $500$M unique tokens from the mixture and repeat them for $R \in \{1, 2, 4, 8, 16, 32\}$ passes under either pure CLM or 50\% MoD.

\begin{figure}[t]
    \centering
    \includegraphics[width=\textwidth]{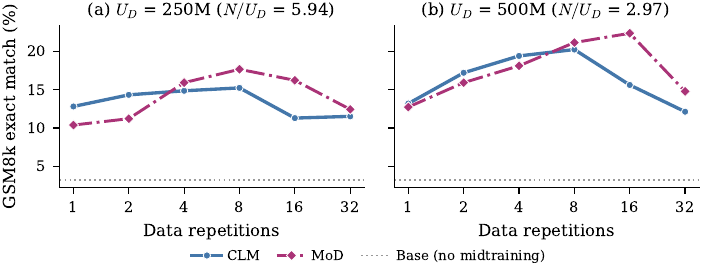}
    \caption{\textbf{OLMo-2-1B midtrained on the Dolmino mix.} GSM8k accuracy (8-shot CoT, greedy) across repetitions of a $250$M- or $500$M-token Dolmino pool, compared against the un-midtrained stage-1 checkpoint.}
    \label{fig:olmo_ladder}
\end{figure}

\para{Results.} Figure~\ref{fig:olmo_ladder} shows the same qualitative crossover observed in our controlled midtraining experiments (Section~\ref{sec:results_midtraining}). Pure CLM is stronger over the first few passes (through $2\times$ at $250$M tokens and $4\times$ at $500$M), peaks around eight passes, and degrades with further repetition. Midtraining with 50\% MoD tolerates additional passes over the pool and reaches a higher peak GSM8k accuracy at both data budgets ($17.7\%$ vs.\ $15.2\%$ at $250$M tokens, and $22.4\%$ vs.\ $20.2\%$ at $500$M tokens).

\para{Experimental details.} We train with a 4{,}096-token context length and a peak learning rate of $7.45 \times 10^{-5}$ with linear decay to zero and no warmup, following the OLMo-2 midtraining recipe~\citep{olmo20242}, using a global batch size of 65{,}536 tokens and AdamW ($\beta_1 = 0.9$, $\beta_2 = 0.95$, weight decay $0.1$). We evaluate the final checkpoint of each run on GSM8k using the standard OLMES~\citep{gu2025olmes} evaluation suite.

\section{Fitting details and independent laws per objective}
\label{app:objective_independent}

\para{Fitting procedure.} We fit the CLM law once to the CLM sweep and reuse it for every comparison in this paper. The irreducible loss $E$ comes from a fit of Chinchilla to CLM's single-epoch runs and is held fixed thereafter; we then fit $H$ to the single-epoch runs and $G$ to all runs with $H$ fixed. For each objective we fit $\pi$ to its single-epoch runs and $\rho$ to all its runs with $\pi$ fixed (and likewise $c$, then $a$, for the fraction law). Every stage minimizes a Huber loss ($\delta = 10^{-3}$) on the logarithm of the loss with a bounded least-squares solver, started from a fixed grid of initial values, keeping the best fit. To quantify uncertainty, we refit the CLM law and each objective's multipliers across 500 bootstrap resamples of our scaling sweep, drawn separately within single-epoch and repeated runs.

\begin{figure}[h]
    \centering
    \includegraphics[width=\textwidth]{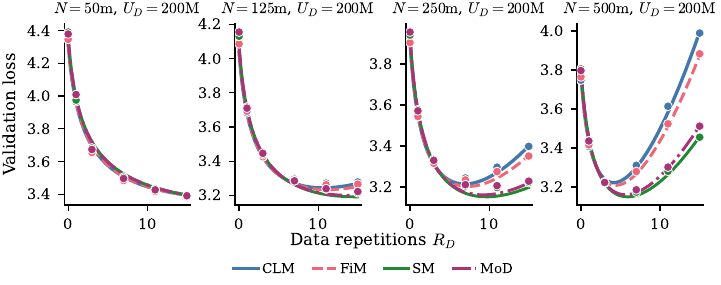}
    \caption{\textbf{The shared law tracks repetition behavior for every objective.} Validation loss versus data repetitions $R_D$ at $U_D = 200$M unique tokens across model sizes; curves are the shared law (Equation~\ref{eq:pi_rho_law}) and points are observed runs.}
    \label{fig:our_law_fit_objectives}
\end{figure}

\para{Independent laws.} Section~\ref{sec:shared_law} describes every objective with CLM's law and two multipliers. As a reference, Table~\ref{tab:objective_independent} fits every coefficient of Equation~\ref{eq:additive_law} separately for each objective. The scaling exponents agree with CLM's within their bootstrap intervals; the scale coefficients $A$, $B$, and $P$ trade off against the exponents, so their intervals are wide even where the predicted losses are tightly constrained. Figure~\ref{fig:our_law_fit_objectives} shows the shared law's predictions against the repeated-data runs at $U_D = 200$M. Table~\ref{tab:objective_law} records the fitted $\pi$ for each objective and compares the fit quality of the shared and independent laws.

\begin{table}[t]
\centering
\caption{\textbf{Fitted multipliers and goodness of fit across objectives.} Fitted single-epoch multiplier $\pi$ and overfitting multiplier $\rho$ (Equation~\ref{eq:pi_rho_law}, with 95\% bootstrap confidence intervals), alongside single-epoch and repeated-data $R^2$ for the shared-exponent law versus independent 8-parameter fits per objective (Table~\ref{tab:objective_independent}).}
\label{tab:objective_law}
\footnotesize
\begin{tabular}{lcccccc}
\toprule
& & & \multicolumn{2}{c}{$R^2$, single epoch} & \multicolumn{2}{c}{$R^2$, repeated} \\
\cmidrule(lr){4-5} \cmidrule(lr){6-7}
Objective & $\pi$ & $\rho$ & Shared (1) & Own (4) & Shared (2) & Own (8) \\
\midrule
CLM & $1$ {\scriptsize (reference)} & $1$ {\scriptsize (reference)} & 0.9977 & 0.9977 & 0.9935 & 0.9935 \\
FIM & $1.002$ {\scriptsize $[0.996, 1.010]$} & $0.897$ {\scriptsize $[0.819, 0.972]$} & 0.9977 & 0.9977 & 0.9947 & 0.9950 \\
SM & $1.015$ {\scriptsize $[1.010, 1.025]$} & $0.537$ {\scriptsize $[0.482, 0.606]$} & 0.9974 & 0.9980 & 0.9966 & 0.9970 \\
MoD & $1.014$ {\scriptsize $[1.007, 1.023]$} & $0.584$ {\scriptsize $[0.525, 0.644]$} & 0.9971 & 0.9977 & 0.9962 & 0.9965 \\
\bottomrule
\end{tabular}
\end{table}

\begin{table}[t]
\centering
\caption{\textbf{Independent scaling law fits per objective.} Parameters of Equation~\ref{eq:additive_law} fit separately to each objective (with $E = 1.7984$ fixed and 95\% bootstrap confidence intervals in brackets). The CLM column gives the reference parameters used in Equations~\ref{eq:pi_rho_law} and~\ref{eq:mixture_law}.}
\label{tab:objective_independent}
\footnotesize
\begin{tabular}{lcccc}
\toprule
& CLM & FIM & SM & MoD \\
\midrule
$A$ & $177$ {\scriptsize $[125, 275]$} & $187$ {\scriptsize $[116, 329]$} & $189$ {\scriptsize $[131, 273]$} & $181$ {\scriptsize $[126, 301]$} \\
$\alpha$ & $0.286$ {\scriptsize $[0.266, 0.316]$} & $0.289$ {\scriptsize $[0.262, 0.328]$} & $0.290$ {\scriptsize $[0.268, 0.314]$} & $0.288$ {\scriptsize $[0.265, 0.322]$} \\
$B$ & $4846$ {\scriptsize $[2925, 6984]$} & $4592$ {\scriptsize $[2481, 6955]$} & $3854$ {\scriptsize $[2696, 5596]$} & $3963$ {\scriptsize $[2434, 6173]$} \\
$\beta$ & $0.426$ {\scriptsize $[0.397, 0.447]$} & $0.423$ {\scriptsize $[0.387, 0.447]$} & $0.413$ {\scriptsize $[0.391, 0.434]$} & $0.414$ {\scriptsize $[0.386, 0.440]$} \\
$P \times 10^{7}$ & $2.01$ {\scriptsize $[0.04, 45.71]$} & $0.89$ {\scriptsize $[0.04, 16.71]$} & $1.45$ {\scriptsize $[0.02, 29.20]$} & $1.07$ {\scriptsize $[0.02, 36.08]$} \\
$\delta$ & $1.613$ {\scriptsize $[1.439, 1.929]$} & $1.709$ {\scriptsize $[1.427, 1.944]$} & $1.696$ {\scriptsize $[1.333, 1.886]$} & $1.644$ {\scriptsize $[1.375, 1.920]$} \\
$\kappa$ & $1.348$ {\scriptsize $[1.199, 1.457]$} & $1.363$ {\scriptsize $[1.142, 1.447]$} & $1.242$ {\scriptsize $[1.077, 1.356]$} & $1.288$ {\scriptsize $[1.086, 1.375]$} \\
$\gamma$ & $0.611$ {\scriptsize $[0.494, 0.721]$} & $0.598$ {\scriptsize $[0.483, 0.689]$} & $0.596$ {\scriptsize $[0.419, 0.702]$} & $0.591$ {\scriptsize $[0.433, 0.700]$} \\
\bottomrule
\end{tabular}
\end{table}

% \clearpage
% \input{checklist.tex}

\end{document}